\pdfoutput=1
\documentclass{article}

\usepackage{arxiv}

\usepackage[utf8]{inputenc}
\usepackage[T1]{fontenc}
\usepackage[numbers,square,sort&compress]{natbib}
\usepackage{xcolor}
\usepackage{hyperref}
\usepackage{url}
\usepackage{booktabs}
\usepackage{multirow}
\usepackage{amsmath,amsfonts,amssymb}
\usepackage{nicefrac}
\usepackage{microtype}
\usepackage{graphicx}
\usepackage{subcaption}
\usepackage[capitalise,noabbrev]{cleveref}

\graphicspath{{imgs/}}
\hypersetup{colorlinks=true, linkcolor=blue!60!black, citecolor=blue!60!black, urlcolor=blue!60!black}

\makeatletter
\renewcommand{\@maketitle}{%
  \vbox{%
    \hsize\textwidth
    \linewidth\hsize
    \vskip 0.1in
    \@toptitlebar
    \centering
    {\LARGE\bfseries \@title\par}
    \@bottomtitlebar
    \def\And{%
      \end{tabular}\hfil\linebreak[0]\hfil%
      \begin{tabular}[t]{c}\bf\rule{\z@}{24\p@}\ignorespaces%
    }
    \def\AND{%
      \end{tabular}\hfil\linebreak[4]\hfil%
      \begin{tabular}[t]{c}\bf\rule{\z@}{24\p@}\ignorespaces%
    }
    \begin{tabular}[t]{c}\bf\rule{\z@}{24\p@}\@author\end{tabular}%
    \vskip 0.3in \@minus 0.1in
  }
}
\makeatother
\title{Tools Inside-Out: Improving Post-Training of\\
  Large Language Models for Function Calling}

\author{%
  Kaisheng Liang\\
  The Hong Kong Polytechnic University\\
  \texttt{kaisheng.liang@connect.polyu.hk}
}

\hypersetup{
  pdftitle={Tools Inside-Out: Improving Post-Training of Large Language Models for Function Calling},
  pdfauthor={Kaisheng Liang},
}

\begin{document}
\maketitle

\begin{abstract}
Function calling is a core capability of large language model (LLM) agents, enabling them to interact with external tools.
A key challenge is deciding whether any available tool can fulfill the user request, especially when a tool looks relevant but cannot fulfill it.
We investigate post-training for direct function calling and find that supervised fine-tuning (SFT) substantially improves accuracy, with limited further gains from DPO or GRPO.
After SFT, the model may still call a tool that looks relevant but cannot fulfill the request.
We propose Tools Inside-Out (TIO), a two-stage post-training framework that selects examples from the existing training data through Reason-Filtered Replay and adds new refusal examples through Hard-Negative Refusals.
To reinforce correct tool use, we prompt the model to reason through training requests, and we replay only the call outputs from correct responses.
To reduce erroneous calls, we replace usable tools with look-alikes that cannot fulfill the same requests and train the model to make no call.
Experiments on Llama and Qwen models show that TIO improves single-turn accuracy on BFCL under both LoRA and full-parameter fine-tuning.
For example, on Llama-3.2-3B-Instruct, our two-stage training improves accuracy from 62.6\% on the original model to 75.0\%, the highest score among the methods compared.
\end{abstract}

\section{Introduction}
\label{sec:intro}

\suppressfloats[t]
\begin{figure}[t]
  \centering
  \begin{subfigure}[t]{3.01in}
    \centering
    \includegraphics[width=3.01in]{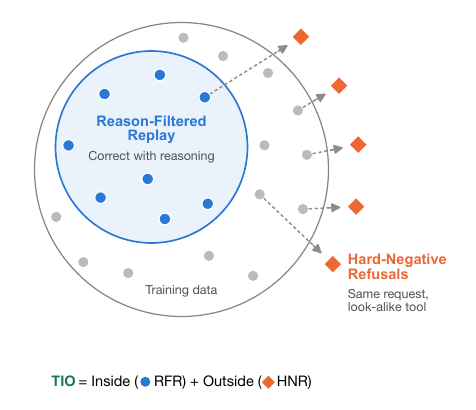}
    \caption{Tools Inside-Out (TIO)}
    \label{fig:overview-concept}
  \end{subfigure}\hfill
  \begin{subfigure}[t]{3.01in}
    \centering
    \includegraphics[width=3.01in]{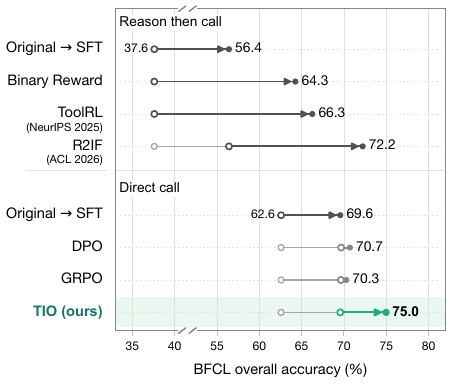}
    \caption{BFCL single-turn accuracy}
    \label{fig:overview-results}
  \end{subfigure}
  \caption{(a) Tools Inside-Out (TIO) selects examples inside the training data and adds new refusal examples outside it.
  (b) On BFCL with Llama-3.2-3B-Instruct, DPO and GRPO bring little further gain over SFT. The second stage of TIO gains 5.4 points over SFT, and TIO achieves higher overall accuracy than the current reason-then-call baselines.
  R2IF and TIO use two training stages, while ToolRL uses one stage.}
  \label{fig:overview}
\end{figure}

Large language model (LLM) agents rely on function calling to interact with external tools.
Function calling is the task of fulfilling a user request through a set of available tools~\citep{schick2023toolformer,patil2024gorilla, patil2025bfcl}.
Based on a set of tool definitions, the model must decide whether the request can be fulfilled.
If a tool can fulfill the request, the model must provide the required arguments, with the correct parameter names and formats.
If none of them can fulfill the request, the model must make no call~\citep{ross2025when2call}.
For example, a user may ask the model to book a train. A tool that looks up schedules may seem relevant, even though none of the available tools can make the reservation.

The model can express a function call in two ways at inference time.
In the reason-then-call setting, the model first generates a reasoning trace and then a call list.
In the direct-call setting, the call list is its entire response, without explicit reasoning.
In both settings, the call list contains the selected tools and their arguments when a call is appropriate, and is empty when no tool can fulfill the request.

Function calling in LLMs is commonly improved through post-training.
Supervised fine-tuning (SFT) first trains the model on reference responses, which may be call lists or reasoning traces followed by call lists.
Direct Preference Optimization (DPO)~\citep{rafailov2023dpo} and Group Relative Policy Optimization (GRPO)~\citep{shao2024deepseekmath} are then used for further training.
DPO learns from pairs of preferred and rejected responses, and GRPO compares rewarded responses sampled for the same request.
ToolRL~\citep{qian2025toolrl} applies GRPO in the reason-then-call setting and rewards valid output structure and correct tool calls.
R2IF~\citep{cheng2026r2if} also uses GRPO and adds rewards for reasoning that helps produce correct calls.

We examine how much further training can improve direct calling after SFT.
On the Berkeley Function Calling Leaderboard (BFCL)~\citep{patil2025bfcl}, SFT substantially improves single-turn accuracy for Llama-3.2-3B-Instruct~\citep{meta2024llama32,grattafiori2024llama3}.
DPO and GRPO yield little additional gain in our experiments.
\Cref{fig:overview-results} presents these results alongside published reason-then-call scores from the R2IF paper.
We then examine two choices for continued SFT: what to put in the training target, and what refusal cases to add.
For the first direction, we compare direct calling with reason-then-call on the same training examples and find that direct calling is better than reason-then-call.
This suggests that the reasoning trace need not be part of the training target.
Reasoning remains useful for selection: we keep an example only when the SFT model produces both a reasoning trace and a correct call.
Separately, the SFT model still returns a call when no tool can fulfill the request.
The model usually makes no call when the tools are unrelated, but makes more erroneous calls when a tool appears applicable.
This motivates adding refusal examples in which a relevant-looking tool cannot fulfill the request.

Based on the above observations, we propose Tools Inside-Out (TIO), which first applies SFT to the original training set and then continues SFT on Reason-Filtered Replay (RFR) and Hard-Negative Refusals (HNR) examples (\cref{fig:overview-concept}).
To reinforce correct tool use, our RFR prompts the model to reason through existing training requests and collects only the call outputs from correct responses.
The reasoning traces help us select examples and are not reused for the next stage of training.
To reduce erroneous calls, our HNR keeps the request fixed, replaces the usable tool with a plausible look-alike that cannot fulfill it, and uses an empty call list as the training target.
The related tools are collected from the training data, and a language model is used to select and check a plausible replacement.
We train on both sets of examples together, and the model outputs calls directly at inference time.
We evaluate TIO on BFCL using three models from the Llama and Qwen families.
The results show that TIO outperforms both current reason-then-call baselines and our direct-call DPO and GRPO variants.

Our contributions are summarized as follows:
\begin{itemize}
  \item We study LLM function calling and find that DPO and GRPO add little beyond SFT for direct calling, and that direct calling is better than reason-then-call.
  This motivates two components of our method: selecting within the current examples, and constructing new ones outside them.
  \item We introduce Tools Inside-Out (TIO), a two-stage method that first applies SFT and then continues SFT with Reason-Filtered Replay (RFR) and Hard-Negative Refusals (HNR).
  RFR uses reasoning traces to keep correct calls from the current data, and HNR builds new examples by replacing a usable tool with a look-alike.
  \item Extensive evaluations on three models from the Llama and Qwen families demonstrate that TIO improves BFCL single-turn accuracy over the corresponding SFT baselines under both LoRA and full-parameter fine-tuning, and surpasses the current reason-then-call baselines.
\end{itemize}

\section{Background and Related Work}
\label{sec:background}

Large language models (LLMs) are pretrained on large corpora and can perform new tasks from instructions or examples in their prompts~\citep{zhao2026survey,brown2020fewshot}.
Applications of LLMs include question answering and summarization~\citep{ouyang2022instructgpt,lewis2020rag,stiennon2020summarization}, code generation~\citep{chen2021codex,le2022coderl,zhuo2025bigcodebench}, and multi-step reasoning~\citep{wei2022chainofthought,wang2023selfconsistency,guo2025deepseekr1}.
Function calling enables LLMs to interact with external tools by selecting appropriate functions and supplying the arguments required to invoke them~\citep{schick2023toolformer,patil2024gorilla}.

\subsection{Function Calling}
\label{sec:function-calling-task}

\textbf{Task.}
The input of the function calling task contains tool definitions and a user request. The output is a Python-style list of calls such as \verb|[get_weather(city="Paris", unit="celsius")]|. When no suitable tool is available, the model outputs \texttt{[]}.
Function-calling questions fall into five categories (\cref{tab:function-calling-categories}).

\begin{table}[!htbp]
  \centering\small
  \caption{Five categories of function-calling questions.}
  \label{tab:function-calling-categories}
  \begin{tabular}{lll}
    \toprule
    Category & Tools provided & Expected behavior \\
    \midrule
    Simple & One & Call it once \\
    Multiple & Multiple & Select the correct tool and call it once \\
    Parallel & One & Call it multiple times \\
    Parallel Multiple & Multiple & Make multiple calls to multiple tools \\
    Irrelevance (should abstain) & Several & Output \texttt{[]} \\
    \bottomrule
  \end{tabular}
\end{table}

\textbf{Function calling in LLMs.}
Early work on function calling includes Gorilla~\citep{patil2024gorilla}, which integrates retrieval with fine-tuning, and ToolLLM~\citep{qin2024toolllm}, which scales tool learning through synthetic instruction data.
Toolink~\citep{qian2024toolink} creates a toolkit, then integrates tool planning and invocation via a chain-of-solving approach.
The difficulty of collecting high-quality training data by hand led to scalable synthetic data pipelines such as APIGen~\citep{liu2024apigen} and ToolACE~\citep{liu2025toolace}. We use ToolACE as our source of training data.
API-Bank~\citep{li2023apibank} evaluates planning, tool retrieval, and API invocation through tool-use dialogues.
BFCL~\citep{patil2025bfcl} is a widely used benchmark that evaluates both whether models call tools correctly and whether they abstain when no suitable tool is available. When2Call~\citep{ross2025when2call} focuses on when models should call tools or abstain.

\subsection{LLM Post-Training}
\label{sec:post-training}

\textbf{SFT.}
Given a prompt $x$ and its tokenized reference answer $y$, let $|y|$ denote the number of target tokens.
SFT minimizes the token-averaged negative log-likelihood over the training set $\mathcal{D}$:
\begin{equation}
  \mathcal{L}_{\text{SFT}}(\mathcal{D}) =
  -\Bigl(\sum_{(x,y)\in\mathcal{D}}\sum_{t=1}^{|y|}
    \log\pi_\theta(y_t \mid x,y_{<t})\Bigr)
  \big/\Bigl(\sum_{(x,y)\in\mathcal{D}}|y|\Bigr).
  \label{eq:sft-loss}
\end{equation}
Here $\pi_\theta$ is the model being trained.
Our proposed TIO uses the same loss and improves the model through the training data.
LIMA~\citep{zhou2023lima} demonstrates that SFT on a small, carefully curated dataset can achieve strong performance.

\textbf{Preference optimization and reinforcement learning.}
DPO~\citep{rafailov2023dpo} and GRPO~\citep{shao2024deepseekmath} are commonly used for further training after SFT.
DPO learns directly from preference pairs. The probability of preferred responses often falls during training~\citep{razin2025unintentional}, and adding their negative log-likelihood to the loss can mitigate this effect~\citep{pang2024iterative}.
GRPO replaces the value model with comparisons within groups of responses. Dr.\ GRPO~\citep{liu2025understanding} identifies biases introduced by length normalization and standard-deviation normalization. \citet{yue2025does} find that reinforcement learning with verifiable rewards mainly redistributes probability among answers the model can already sample.
We observe both a decline in the probability of preferred responses and a redistribution of probability in function calling.

\subsection{Reasoning and Training Data}
\label{sec:reasoning-and-training-data}

\textbf{Training function calling with reasoning and reinforcement learning.}
ReAct~\citep{yao2023react} interleaves reasoning traces with actions to interact with external environments.
Program of Thoughts prompting~\citep{chen2023pot} delegates numerical computation to an external program interpreter.
Recent work treats function calling as a policy optimization problem. The model first writes its reasoning and then produces a call, and it is trained with GRPO.
ToolRL~\citep{qian2025toolrl} and Nemotron-Research-Tool-N1~\citep{zhang2026nemotron} reward output format and call correctness. R2IF~\citep{cheng2026r2if} adds a reward for how much the reasoning helps produce the call.
\citet{yin2026reasoningtrap} find that enhancing reasoning through post-training or eliciting it at inference can increase tool hallucination when suitable tools are unavailable.
We compare reason-then-call training and direct-call training, and use reasoning only to select training examples.

\textbf{Training data.}
LESS~\citep{xia2024less} uses gradient similarity to select instruction data for targeted capabilities.
STaR~\citep{zelikman2022star} has the model generate reasoning and answers, then uses correct examples together with their reasoning to teach the model to reason.
Our Reason-Filtered Replay uses reasoning solely to select examples for replay. The training examples contain only the original prompts and calls.
ToolBeHonest~\citep{zhang2024toolbehonest} evaluates tool hallucination in settings with missing tools or tools with limited functionality.
Our Hard-Negative Refusals introduces hard negatives into refusal data by constructing refusal examples with tools from the same domain that look applicable but cannot fulfill the request.

\section{Analysis and Motivation}
\label{sec:analysis-and-motivation}

We examine why DPO and GRPO yield little improvement after SFT.
We then examine how the remaining errors in deciding when to call a tool motivate our TIO.
Here, we use Llama-3.2-3B-Instruct with attention-only LoRA unless otherwise specified.
\Cref{sec:experimental-setup} describes the data, training, and metrics.

\subsection{DPO and GRPO After SFT}
\label{sec:post-sft-analysis}

\begin{figure}[!htbp]
  \centering
  \includegraphics[width=0.85\linewidth]{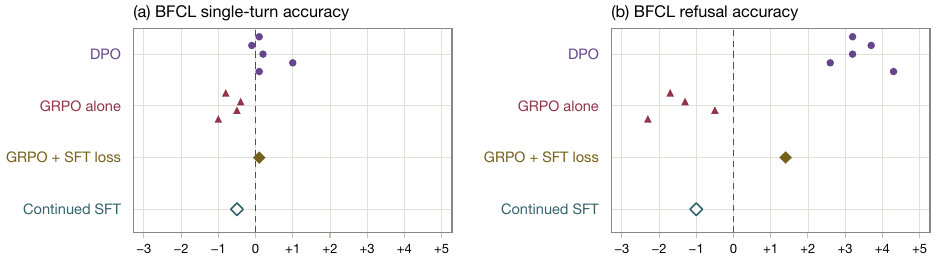}
  \caption{Percentage-point changes in BFCL single-turn accuracy (a) and refusal accuracy (b) for Llama-3.2-3B-Instruct relative to the shared SFT checkpoint.
    Each marker represents one training configuration.
    The bottom two rows compare GRPO with an added SFT loss and continued SFT using the same training examples and number of optimizer updates.}
  \label{fig:post-sft-bfcl}
\end{figure}

We start all DPO and GRPO runs from the same direct-call SFT checkpoint.
Across the reported variants, BFCL single-turn accuracy remains within about one percentage point of the SFT baseline, as shown in \cref{fig:post-sft-bfcl}(a).
GRPO with an added SFT loss yields only a small overall gain over continued SFT on the same training examples for the same number of updates.
In \cref{fig:post-sft-bfcl}(b), all reported DPO variants improve refusal accuracy, and the variants trained with GRPO alone lower it.
\Cref{app:dpo,app:grpo} provide the training configurations, full results, and diagnostics.

DPO rewards a wider log-probability gap between preferred and rejected responses to the same prompt.
In our DPO hyperparameter sweep, the mean log probabilities of both preferred and rejected responses fall.
Rejected responses lose more probability, so the preference margin widens.
The preferred-response log probability also falls when we add reference answers for questions with no sampled correct response, and when we add an SFT term to the loss.

In the GRPO run that scales advantages by the standard deviation of group rewards, mean training reward rises, and output entropy falls.
On our held-out ToolACE test set, most greedy outputs remain identical to those of the SFT checkpoint.
This pattern indicates that probability concentrates on responses the model already preferred, so a higher training reward need not change the greedy answers.
Groups in which all sampled responses receive the same reward also become more common.
Such groups have zero relative advantage, so fewer groups contribute a learning signal.

\subsection{Motivation: Learning When to Call}
\label{sec:motivation}

\begin{figure}[!htbp]
  \centering
  \includegraphics[width=0.85\linewidth]{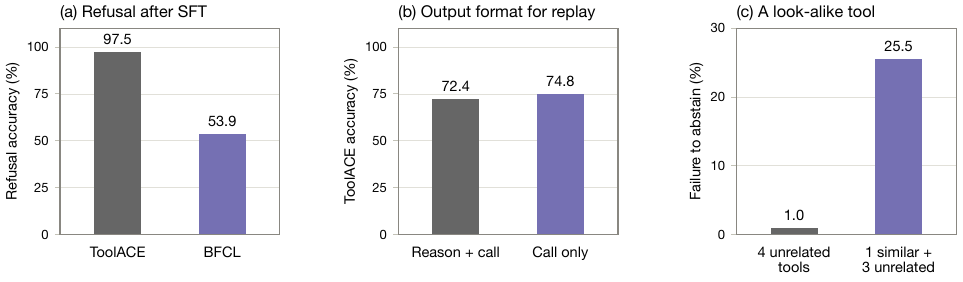}
  \caption{
    Three observations behind our TIO.
    (a) Refusal accuracy of the SFT model on held-out ToolACE and BFCL.
    (b) Held-out ToolACE accuracy after continued training on reasoning followed by calls, or on calls alone.
    (c) Failure-to-abstain rate with four unrelated tools, or with one similar tool that cannot fulfill the request.
    }
  \label{fig:motivation}
\end{figure}

On held-out ToolACE refusal examples, where most requests are paired with unrelated tools, the SFT model almost always abstains correctly.
The same checkpoint has much lower refusal accuracy on BFCL (\cref{fig:motivation}(a)).

The DPO and GRPO results in \cref{sec:post-sft-analysis} show that continued training can change BFCL refusal accuracy.
On the original refusal training examples, the SFT model answers correctly in 99.4\% of samples, leaving few incorrect responses to pair with correct ones in DPO or to create reward differences within GRPO groups.
We therefore examine which existing examples to replay and which refusal cases to add.
Our goal is to improve abstention when no available tool can fulfill a request and preserve accuracy when a call is appropriate.

We first ask whether teaching the model to reason before making a tool call improves accuracy.
On the same replay examples, training on calls alone yields higher accuracy than training on reasoning followed by calls (\cref{fig:motivation}(b)).
This leads us to retain direct calls rather than reason-then-call.
We consider using reasoning only to select training examples.
When the SFT model reasons through a training request and produces a correct call, we can select that example and replay the call in the original format.
This is the idea behind our Reason-Filtered Replay (\cref{sec:rfr}).

The SFT model already abstains reliably when the available tools are clearly unrelated to the request.
We ask whether it still abstains when one of the four tools looks relevant but cannot fulfill the request.
With such a tool in the set, the failure-to-abstain rate rises from 1.0\% to 25.5\% (\cref{fig:motivation}(c)).
This suggests that the model relies on whether a tool looks relevant, even when that tool cannot fulfill the request.
Our Hard-Negative Refusals (\cref{sec:hnr}) adds refusal examples that require the model to make this distinction.

\section{Methodology: Tools Inside-Out}
\label{sec:methodology}

\begin{figure}[tbp]
  \centering
  \includegraphics[width=\linewidth]{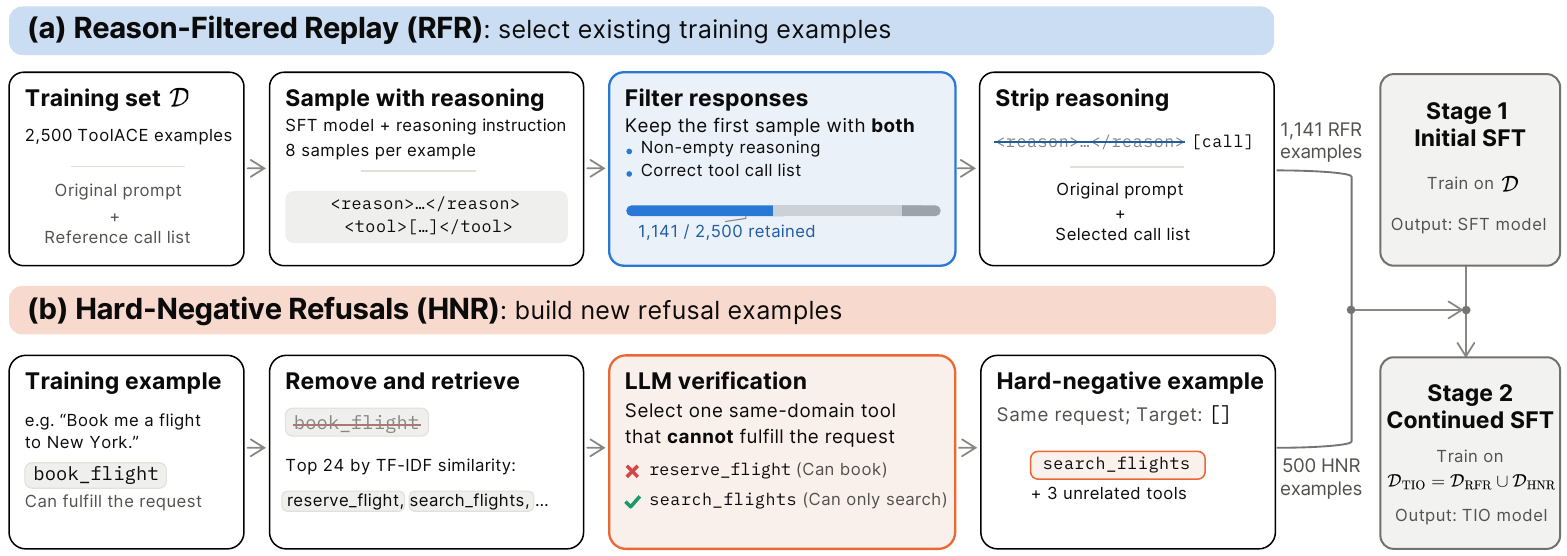}
  \caption{\textbf{Overview of Tools Inside-Out (TIO).}
    (a) Reason-Filtered Replay selects training examples based on nonempty reasoning and call-list correctness, retaining only the selected call lists as training targets. The illustrated counts are from Llama-3.2-3B with attention-only LoRA.
    (b) Hard-Negative Refusals constructs challenging refusal examples using plausible but unusable tools, illustrated here through TF-IDF retrieval.
    The two datasets are combined for continued SFT in the direct-call format.}
  \label{fig:tio-method}
\end{figure}

Building on the findings in \cref{sec:motivation}, we propose \textbf{Tools Inside-Out (TIO)}, a post-training framework designed to improve the model's understanding of the scope of available tools.
As illustrated in \cref{fig:tio-method}, TIO introduces two complementary mechanisms.
\textbf{Reason-Filtered Replay (RFR)} reinforces correct function-calling decisions through reasoning-guided selection of existing training examples.
\textbf{Hard-Negative Refusals (HNR)} addresses requests outside the scope of available tools by constructing challenging refusal examples with plausible but unusable tools.
Training proceeds in two stages.
The first stage applies SFT to the original training set and produces an initial SFT checkpoint.
The second stage starts from this checkpoint and continues SFT on the RFR and HNR training examples in the direct-call format.

\subsection{Inside the Scope: Reason-Filtered Replay}
\label{sec:rfr}

Reason-Filtered Replay (RFR) uses reasoning to select examples for continued SFT in the direct-call format (\cref{fig:tio-method}(a)).
Let $\mathcal{D}=\{(x_i,y_i^*)\}_{i=1}^N$ denote the original training set, where $x_i$ is the prompt and $y_i^*$ is the reference call list.
For each example, we append a reasoning instruction to the system prompt and draw $K=8$ responses from the SFT checkpoint at a temperature of 1.0.
The instruction specifies the format shown below, where $j=1,\ldots,K$ indexes the responses to prompt $x_i$ in sampling order.
\[
  \texttt{<reason>}\,r_{ij}\,\texttt{</reason>}
  \quad
  \texttt{<tool>}\,c_{ij}\,\texttt{</tool>}
\]
Here $r_{ij}$ is the reasoning trace and $c_{ij}$ is the predicted tool-call list, which is empty for a refusal. \Cref{app:rfr-data} gives the exact instruction.

For each prompt, we retain the first response in sampling order with a nonempty reasoning trace and a tool-call list that the ToolACE scorer marks as fully correct against $y_i^*$.
Let $\operatorname{match}(c,y^*)\in\{0,1\}$ equal $1$ if call counts, function names, and arguments match, and $0$ otherwise. The scorer ignores call and argument order.
Let $J_i$ be the set of indices satisfying both conditions. Because $j$ follows sampling order, $\min J_i$ is the first qualifying sample. The replay dataset is
\begin{equation}
  \begin{aligned}
    J_i &= \bigl\{j \in \{1,\ldots,K\} \mid
      r_{ij} \neq \varnothing,\ \operatorname{match}(c_{ij},y_i^*)=1\bigr\}, \\
    \mathcal{D}_{\text{RFR}} &= \bigl\{(x_i,c_{i,\min J_i}) \mid 1 \le i \le N,\ J_i \neq \varnothing\bigr\}.
  \end{aligned}
  \label{eq:rfr-data}
\end{equation}
Each replay example pairs the original prompt $x_i$ with the selected call list. The added instruction and the reasoning trace are discarded before continued fine-tuning.

We construct a separate replay set from each SFT checkpoint.
For Llama-3.2-3B with attention-only LoRA, RFR retains 1,141 of the 2,500 training questions (\cref{fig:tio-method}(a)).
Among the excluded questions, 1,078 yield correct call lists only in responses with missing or empty reasoning traces.
\Cref{tab:app-rfr-counts} reports the number of retained examples by category for the main runs.

The reasoning requirement may favor examples whose call arguments are explicitly stated in the request. In the Qwen replay sets, about 89\% of string argument values appear verbatim in the request, compared with 66--70\% among excluded examples. \Cref{sec:live-call-tradeoff} examines how this pattern may relate to argument errors on live calls.

\subsection{Outside the Scope: Hard-Negative Refusals}
\label{sec:hnr}

Hard-Negative Refusals (HNR) constructs refusal examples in which a relevant-looking tool cannot fulfill the request (\cref{fig:tio-method}(b)).
We select 250 Simple and 250 Multiple examples from the ToolACE training set and index these 500 source examples by $s=1,\ldots,500$.
We use only these two categories because each reference answer contains a single call to one tool.
For source example $s$, let $q_s$ be the request, $\mathcal{T}_s$ its original tool set, and $t_s^\star$ the tool used in the reference call.
We replace the original tool set with four distinct tools and assign an empty call list (\texttt{[]}) as the target.
The ordinary and hard-negative versions share three unrelated tools $\mathcal{B}_s$ drawn from the training tools.
In the ordinary version, the fourth tool is an unrelated tool $u_s$ drawn from the training tools; in the hard-negative version, it is a plausible alternative $\tilde{t}_s$.
Each tool appears in at most five examples, and the ordinary tool descriptions are matched in length to those of the paired hard-negative example.
We write each constructed example as a triple $z_s$, whose third component is already the empty call list:
\[
  \begin{aligned}
    z_s^{\mathrm{ord}}  &= \bigl(q_s,\;\mathcal{B}_s\cup\{u_s\},\;[\,]\bigr), \\
    z_s^{\mathrm{hard}} &= \bigl(q_s,\;\mathcal{B}_s\cup\{\tilde{t}_s\},\;[\,]\bigr).
  \end{aligned}
\]
For SFT, we form the prompt from the request and the tool definitions in $z_s$, and we keep that third component as the target.
The hard-negative prompt $x_s^{\mathrm{hard}}$ therefore contains $q_s$ and $\mathcal{B}_s\cup\{\tilde{t}_s\}$, and the training pair is $(x_s^{\mathrm{hard}},[\,])$.

The tools $\mathcal{B}_s$ and $u_s$ are unrelated tools from the training tool pool $\mathcal{P}$. We obtain candidates for $\tilde{t}_s$ from the same pool by using request-specific TF-IDF retrieval~\citep{salton1988term}, considering previously reviewed tools, and searching by keyword.
By previously reviewed tools, we mean tools whose definitions were already examined when the hard-negative examples were first constructed.
For TF-IDF (term frequency--inverse document frequency) retrieval, let $\tau(t)$ denote the name and description of tool $t$, and let $\phi$ map text to its TF-IDF vector.
We rank tools outside the original set by cosine similarity to a query that concatenates the reference tool text with the request.
In the formula below, $\oplus$ denotes text concatenation, and $\operatorname{Top}_{24}$ returns the 24 tools with the highest cosine similarity.
\begin{equation}
  \mathcal{C}_s^{\mathrm{TFIDF}} =
  \underset{t \in \mathcal{P}\setminus\mathcal{T}_s}{\operatorname{Top}_{24}}
  \,\cos\bigl(\phi(\tau(t)),\,\phi(\tau(t_s^\star)\oplus q_s)\bigr).
  \label{eq:hnr-candidates}
\end{equation}
A language-model reviewer selects a plausible replacement $\tilde{t}_s$ after checking that the resulting tool set cannot fulfill $q_s$ with a single tool or a combination of tools.
TIO uses the 500 hard-negative pairs, $\mathcal{D}_{\text{HNR}}=\{(x_s^{\mathrm{hard}},[\,])\}_{s=1}^{500}$.
The ordinary versions are converted in the same way and serve as matched controls in \cref{sec:hnr-ablation}.
\Cref{app:hnr-data} reports the candidate sources, label audit, and difficulty checks before continued fine-tuning.

\subsection{Training with RFR and HNR}
\label{sec:tio-training}

Starting from an SFT checkpoint, TIO integrates the two complementary sources of supervision into a single stage of continued fine-tuning.
RFR reinforces correct function-calling decisions through selected examples from the original training set, while HNR introduces challenging refusal examples that require the model to distinguish tool relevance from actual capability.

For each model $m$, we construct a model-specific replay dataset $\mathcal{D}_{\text{RFR}}^{(m)}$ using its corresponding SFT checkpoint and combine it with the shared hard-negative refusal dataset $\mathcal{D}_{\text{HNR}}$.
The training dataset and objective are
\begin{equation}
  \begin{aligned}
    \mathcal{D}_{\text{TIO}}^{(m)} &=
      \mathcal{D}_{\text{RFR}}^{(m)} \cup \mathcal{D}_{\text{HNR}}, \\
    \mathcal{L}_{\text{TIO}}^{(m)} &=
      \mathcal{L}_{\text{SFT}}\bigl(\mathcal{D}_{\text{TIO}}^{(m)}\bigr).
  \end{aligned}
  \label{eq:tio-loss}
\end{equation}
Both datasets follow the direct-call format, allowing us to optimize the model using the standard completion-only SFT objective in \cref{eq:sft-loss}.
For the LoRA experiments, we merge the initial SFT adapter into the model weights and train a newly initialized adapter with the same placement, rank, and learning rate as in the first stage.
The detailed training configurations are provided in \cref{app:lora-recipe}.

\section{Experiments}
\label{sec:experiments}

\subsection{Experimental Setup}
\label{sec:experimental-setup}

\textbf{Datasets.}
We construct a training set of 2,500 examples and a held-out test set of 1,000 examples from ToolACE~\citep{liu2025toolace}.
Both sets are balanced across the five function-calling categories in \cref{tab:function-calling-categories}.
Refusal examples are constructed by pairing user requests with tool sets drawn from other examples.

\textbf{Models.}
We evaluate TIO on Llama-3.2-3B-Instruct~\citep{meta2024llama32,grattafiori2024llama3}, Qwen2.5-3B-Instruct, and Qwen2.5-7B-Instruct~\citep{yang2024qwen25}, using the same initial training set for all three models.
The resulting TIO training sets contain 1,641, 2,078, and 2,460 examples, respectively.

\textbf{Training Details.}
For the main experiments, we use a fixed LoRA configuration with rank 16, scaling parameter $\alpha=32$, and dropout 0.05 on the query, key, value, and output projections in the attention layers.
The initial SFT stage trains on the original dataset for two epochs, followed by two additional epochs on the TIO dataset defined in \cref{sec:tio-training}.
Both stages use AdamW with a learning rate of $2\times10^{-4}$, cosine decay with 10 warmup steps, an effective batch size of 16, and a maximum sequence length of 2,560 tokens.
For each model, we report the mean over three continuation runs with different random seeds from a shared SFT checkpoint.
\Cref{app:lora-recipe,app:lora-results} provide further training details and seed-level results.

\textbf{Evaluation Metrics.}
We evaluate on the held-out ToolACE set and the single-turn portion of BFCL v4~\citep{patil2025bfcl}.
The ToolACE scorer checks function names and arguments against the reference answers.
Following the official BFCL scoring and aggregation rules, we report non-live call accuracy, live call accuracy, refusal accuracy, and their mean as overall single-turn accuracy.
Refusal accuracy is the unweighted mean of non-live and live refusal accuracies.

\textbf{Evaluation Prompts.}
We use the official BFCL prompt for Llama.
For Qwen, we append the refusal instruction used during training after the function list.
This instruction requires an empty call list (\texttt{[]}) when no tool can fulfill the request or a required argument is missing.
We use the same evaluation prompt across all checkpoints of each model.
Results under both prompt conditions are provided in \cref{app:full-parameter,app:prompt-sensitivity}.

\textbf{Baselines.}
We use supervised fine-tuning (SFT) with LoRA~\citep{hu2022lora} as our direct-call baseline.
We also evaluate DPO~\citep{rafailov2023dpo} and GRPO~\citep{shao2024deepseekmath} after SFT, as detailed in \cref{sec:post-sft-analysis,app:post-training}.
For reason-then-call methods, we compare with R2IF~\citep{cheng2026r2if} and its reinforcement learning baselines, Binary Reward and ToolRL~\citep{qian2025toolrl}.

\subsection{Main Results}
\label{sec:main-results}

\Cref{tab:bfcl-llama,tab:bfcl-qwen3b,tab:bfcl-qwen7b} report BFCL single-turn results for the pretrained base model, its attention-only LoRA SFT checkpoint, and TIO.
The TIO rows report averages over three runs from the same SFT checkpoint.
The ``Reason then call'' rows reproduce the published R2IF results, and the ``Direct call'' rows use our evaluation protocol.

\begin{table}[!htbp]
  \centering\small
  \caption{BFCL single-turn accuracy in percent for Llama-3.2-3B-Instruct.}
  \label{tab:bfcl-llama}
  \begin{tabular}{llcccc}
    \toprule
    Category & Method & {Non-live Calls} & {Live Calls} & {Refusal} & {Overall} \\
    \midrule
    \multirow{5}{*}{Reason then call} & Base model & 40.5 & 18.2 & 54.1 & 37.6 \\
    & SFT & 60.2 & 33.5 & 75.6 & 56.4 \\
    & Binary Reward & 65.4 & 37.1 & 90.3 & 64.3 \\
    & ToolRL & 68.1 & 45.0 & 85.7 & 66.3 \\
    & R2IF & 69.4 & 56.2 & 91.0 & 72.2 \\
    \midrule
    \multirow{3}{*}{Direct call} & Base model & 85.9 & 61.7 & 40.1 & 62.6 \\
    & LoRA SFT & 86.5 & 68.1 & 54.1 & 69.6 \\
    & TIO & 86.9 & 64.4 & 73.7 & {\textbf{75.0}} \\
    \bottomrule
  \end{tabular}
\end{table}

\begin{table}[!htbp]
  \centering\small
  \caption{BFCL single-turn accuracy in percent for Qwen2.5-3B-Instruct.}
  \label{tab:bfcl-qwen3b}
  \begin{tabular}{llcccc}
    \toprule
    Category & Method & {Non-live Calls} & {Live Calls} & {Refusal} & {Overall} \\
    \midrule
    \multirow{5}{*}{Reason then call} & Base model & 30.5 & 35.1 & 92.4 & 52.7 \\
    & SFT & 31.2 & 40.5 & 83.6 & 51.8 \\
    & Binary Reward & 31.7 & 39.9 & 98.6 & 56.7 \\
    & ToolRL & 28.0 & 27.7 & 98.6 & 51.4 \\
    & R2IF & 31.8 & 43.1 & 98.3 & 57.7 \\
    \midrule
    \multirow{3}{*}{Direct call} & Base model & 80.8 & 66.0 & 72.2 & 73.0 \\
    & LoRA SFT & 85.5 & 70.9 & 63.4 & 73.3 \\
    & TIO & 86.3 & 70.9 & 74.9 & {\textbf{77.4}} \\
    \bottomrule
  \end{tabular}
\end{table}

\begin{table}[!htbp]
  \centering\small
  \caption{BFCL single-turn accuracy in percent for Qwen2.5-7B-Instruct.}
  \label{tab:bfcl-qwen7b}
  \begin{tabular}{llcccc}
    \toprule
    Category & Method & {Non-live Calls} & {Live Calls} & {Refusal} & {Overall} \\
    \midrule
    \multirow{5}{*}{Reason then call} & Base model & 55.5 & 56.1 & 87.9 & 66.5 \\
    & SFT & 57.1 & 51.3 & 96.0 & 68.1 \\
    & Binary Reward & 55.1 & 60.0 & 96.9 & 70.7 \\
    & ToolRL & 57.5 & 61.6 & 95.6 & 71.6 \\
    & R2IF & 59.5 & 63.3 & 93.6 & 72.1 \\
    \midrule
    \multirow{3}{*}{Direct call} & Base model & 85.4 & 74.8 & 75.8 & 78.7 \\
    & LoRA SFT & 89.2 & 77.8 & 72.7 & 79.9 \\
    & TIO & 88.5 & 73.1 & 81.9 & {\textbf{81.2}} \\
    \bottomrule
  \end{tabular}
\end{table}

\textbf{Improvements over SFT.}
TIO consistently improves BFCL single-turn accuracy over the corresponding LoRA SFT checkpoints, achieving gains of 5.4, 4.1, and 1.3 percentage points on Llama-3.2-3B, Qwen2.5-3B, and Qwen2.5-7B, respectively.
All three continuation runs for each model outperform their shared SFT checkpoint.
On Llama-3.2-3B, the improvement substantially exceeds those observed with DPO and GRPO in \cref{sec:post-sft-analysis}, demonstrating the effectiveness of continued SFT with our selected and constructed training data.

\textbf{Comparison with Reason-Then-Call Methods.}
TIO achieves the highest overall accuracy among the methods compared on all three models, reaching 75.0\%, 77.4\%, and 81.2\%, respectively.
These results exceed the published R2IF scores by 2.8, 19.7, and 9.1 percentage points.
TIO achieves higher accuracy on both non-live and live calls across all three models, while R2IF achieves higher refusal accuracy.
These results show that direct function calling with supervised fine-tuning can outperform existing reason-then-call methods.

\textbf{Improved Refusal Accuracy.}
The overall gains of TIO are primarily driven by improvements in refusal accuracy, ranging from 9.2 to 19.6 percentage points across the three models.
On both Qwen models, TIO also recovers and surpasses the refusal accuracy of the pretrained models after the decline observed during initial SFT.
Non-live call accuracy remains within 0.8 percentage points of the SFT baseline across all three models.
These observations align with our motivation to improve the model's ability to determine when tool calling is appropriate.

\textbf{Performance Trade-offs.}
TIO preserves live call accuracy on Qwen2.5-3B, while decreases of 3.7 and 4.7 percentage points are observed on Llama-3.2-3B and Qwen2.5-7B, respectively.
The decline in live call accuracy largely accounts for the smaller overall gain on Qwen2.5-7B.
These live-call errors mainly take two forms: refusing questions that require a call, and copying argument values from the request without the format required by the tool.
\Cref{sec:live-call-tradeoff} examines these errors in more detail.

\subsection{Full-Parameter Fine-Tuning}
\label{sec:full-parameter-results}

\textbf{Experimental Setup.}
To investigate whether the benefits of TIO extend to full-parameter fine-tuning, we repeat the two-stage training procedure on all three models, updating all model parameters in both stages.
We use the same RFR and HNR training datasets constructed for the LoRA experiments.
Both stages use a learning rate of $3\times10^{-6}$, two training epochs, and an effective batch size of 32.

\begin{table}[!htbp]
  \centering\small
  \caption{BFCL single-turn accuracy in percent for full-parameter SFT and TIO.}
  \label{tab:full-parameter-main}
  \begin{tabular}{lccccc}
    \toprule
    Model & Training stage & Non-live Calls & Live Calls & Refusal & Overall \\
    \midrule
    Llama-3.2-3B & SFT & 86.9 & 69.7 & 50.9 & 69.1 \\
    & TIO & 86.8 & 62.8 & 75.8 & \textbf{75.1} \\
    \midrule
    Qwen2.5-3B & SFT & 86.6 & 71.9 & 60.3 & 72.9 \\
    & TIO & 85.3 & 70.4 & 74.7 & \textbf{76.8} \\
    \midrule
    Qwen2.5-7B & SFT & 89.1 & 77.0 & 67.8 & 78.0 \\
    & TIO & 88.6 & 72.0 & 77.2 & \textbf{79.2} \\
    \bottomrule
  \end{tabular}
\end{table}

\textbf{Results.}
As shown in \cref{tab:full-parameter-main}, TIO consistently improves overall BFCL accuracy under full-parameter fine-tuning, achieving gains of 6.0, 3.9, and 1.2 percentage points over the corresponding SFT checkpoints on Llama-3.2-3B, Qwen2.5-3B, and Qwen2.5-7B, respectively.
These improvements are comparable in magnitude to those observed in the LoRA experiments.
Refusal accuracy also increases by 24.9, 14.4, and 9.4 percentage points, respectively.
These results provide further evidence that our TIO can benefit both parameter-efficient and full-parameter fine-tuning.
\Cref{app:full-parameter} presents additional training details and results under alternative evaluation prompts.

\section{Ablation Studies}
\label{sec:ablations}

We conduct ablation studies using Llama-3.2-3B-Instruct with attention-only LoRA to examine the effectiveness of RFR and HNR, both individually and jointly.
We further analyze the errors underlying the observed trade-offs in live call accuracy.
Additional ablation results for the Qwen models are provided in \cref{app:prompt-sensitivity}.

\subsection{Effectiveness of TIO Components}
\label{sec:component-ablation}

To evaluate the contribution of each TIO component, we compare three continued SFT settings starting from a shared SFT checkpoint.
RFR-only uses the selected replay examples, and HNR-only augments the original training set with 500 hard-negative refusal examples.
TIO combines the RFR-selected examples with the same 500 hard negatives, as shown in \cref{tab:tio-component-ablation}.

\begin{table}[!htbp]
  \centering\small
  \caption{Component ablation on Llama-3.2-3B-Instruct. Scores are BFCL single-turn percentages.}
  \label{tab:tio-component-ablation}
  \begin{tabular}{lcccc}
    \toprule
    Training setting & {Non-live Calls} & {Live Calls} & {Refusal} & {Overall} \\
    \midrule
    LoRA SFT & 86.5 & 68.1 & 54.1 & 69.6 \\
    RFR only & 87.5 & 67.3 & 59.8 & 71.6 \\
    HNR only & 85.5 & 66.7 & 60.4 & 70.9 \\
    TIO & 86.9 & 64.4 & 73.7 & {\textbf{75.0}} \\
    \bottomrule
  \end{tabular}
\end{table}

Both RFR and HNR individually improve overall accuracy over the SFT checkpoint by 2.0 and 1.3 percentage points, respectively.
Combining them raises overall accuracy to 75.0\%, yielding a 5.4-point improvement that exceeds the sum of the individual gains.
TIO also achieves 73.7\% refusal accuracy, exceeding RFR-only and HNR-only by 13.9 and 13.3 percentage points, respectively.

Additional ablations on Qwen2.5-3B and Qwen2.5-7B use a common continuation procedure for all three settings (\cref{tab:app-qwen-prompt}).
TIO outperforms both individual components in overall accuracy on both Qwen models under both evaluation prompt conditions.
These findings support the complementary roles of RFR and HNR in learning when to call a tool, with RFR reinforcing correct decisions and HNR providing challenging examples of when to abstain.

\subsection{Effect of Reason-Filtered Replay}
\label{sec:rfr-ablation}

To examine the effectiveness of RFR, we compare its selected training examples with three replay baselines using the same SFT checkpoint and continuation training recipe.
The category-matched random baseline samples 1,141 examples from the original training set while matching the category proportions of the RFR dataset.
The unstratified random baseline samples the same number uniformly at random across the original training set.
The full replay baseline retains all 2,500 training examples.

\begin{table}[!htbp]
  \centering\small
  \caption{Replay selection controls on Llama-3.2-3B-Instruct. Scores are BFCL single-turn percentages.}
  \label{tab:rfr-ablation}
  \begin{tabular}{lcccc}
    \toprule
    Training data & {Non-live Calls} & {Live Calls} & {Refusal} & {Overall} \\
    \midrule
    LoRA SFT & 86.5 & 68.1 & 54.1 & 69.6 \\
    All 2,500 examples & 86.0 & 65.8 & 51.8 & 67.8 \\
    1,141 random, category-matched & 86.7 & 67.1 & 48.2 & 67.3 \\
    1,141 random, unstratified & 86.9 & 67.0 & 51.1 & 68.3 \\
    1,141 RFR-selected & 87.5 & 67.3 & 59.8 & {\textbf{71.6}} \\
    \bottomrule
  \end{tabular}
\end{table}

As shown in \cref{tab:rfr-ablation}, RFR achieves the highest overall accuracy of 71.6\%.
Each RFR run outperforms every run of the three replay baselines (\cref{tab:app-llama-ablation-seeds}).
All three replay baselines yield lower overall accuracy than the initial SFT checkpoint, with full replay reducing accuracy from 69.6\% to 67.8\%.
Compared with category-matched random replay, RFR improves overall accuracy by 4.2 percentage points, computed before rounding, and refusal accuracy by 11.6 percentage points under the same sample count and category proportions.
On Qwen2.5-3B, RFR also outperforms category-matched random replay under both evaluation prompt conditions (\cref{tab:app-qwen-prompt}).
These results support the effectiveness of reasoning-based example selection for improving continued SFT.

\subsection{Effect of Hard-Negative Refusals}
\label{sec:hnr-ablation}

To evaluate the contribution of hard negatives, we compare HNR with the matched ordinary refusal examples introduced in \cref{sec:hnr}.
Each pair shares the same request, three unrelated tools, and an empty call target. The fourth tool is either unrelated to the request or plausible but unusable.
We add 500 examples of either type to the full training set or to the RFR-selected replay set, keeping the number of training examples fixed within each comparison.

\begin{table}[!htbp]
  \centering\small
  \caption{Ordinary and hard-negative refusals on Llama-3.2-3B-Instruct. Scores are BFCL single-turn percentages.}
  \label{tab:hnr-ablation}
  \begin{tabular}{llcccc}
    \toprule
    Training data & Ablation & Non-live Calls & Live Calls & Refusal & Overall \\
    \midrule
    LoRA SFT & -- & 86.5 & 68.1 & 54.1 & 69.6 \\
    \midrule
    \multirow{2}{*}{Original training set} & + Ordinary refusals & 85.3 & 66.3 & 50.6 & 67.4 \\
    & + Hard-negative refusals & 85.5 & 66.7 & 60.4 & 70.9 \\
    \midrule
    \multirow{2}{*}{RFR-selected examples} & + Ordinary refusals & 87.4 & 66.4 & 58.8 & 70.9 \\
    & + Hard-negative refusals (TIO) & 86.9 & 64.4 & 73.7 & {\textbf{75.0}} \\
    \bottomrule
  \end{tabular}
\end{table}

As shown in \cref{tab:hnr-ablation}, replacing ordinary refusal examples with hard negatives improves overall accuracy by 3.5 and 4.1 percentage points for the full training set and the RFR-selected set, respectively.
Refusal accuracy improves by 9.8 and 14.9 percentage points, and each hard-negative run answers more refusal questions correctly than every ordinary-refusal run within the same replay setting (\cref{tab:app-llama-ablation-seeds}).
On Qwen2.5-3B, HNR also improves overall and refusal accuracy over the ordinary refusal baseline under both evaluation prompt conditions (\cref{tab:app-qwen-prompt}).
These results show that HNR provides effective and informative supervision for learning when to abstain.

\subsection{Analysis of Live Call Errors}
\label{sec:live-call-tradeoff}

To understand the trade-offs in live call accuracy observed in \cref{sec:main-results}, we examine two recurring types of errors.

\textbf{Over-Refusal.}
On Llama-3.2-3B, TIO returns an empty call list on an average of about 42 of the 1,351 live questions that require a call, compared with one for the SFT checkpoint and about three for RFR combined with ordinary refusals.
These additional empty responses account for most of the increase in live call errors when hard negatives replace ordinary refusals in the RFR setting.

\textbf{Argument Formatting Errors.}
Some tools require arguments in a specified format, such as ``San Diego, CA,'' while the model may copy ``San Diego'' directly from the user request.
In a Llama RFR run, 15 of 26 new string argument errors omit a suffix required by the tool specification.
On Qwen2.5-7B, the number of incomplete string values rises from 28 to 72 after TIO under the added instruction, and an increase is also observed with RFR alone (\cref{app:prompt-sensitivity}).
In the original ToolACE training set, 83.7\% of string argument values appear verbatim in the user request, and RFR further favors examples with such values.
This preference may reinforce verbatim argument copying even when the tool specification requires an adjusted value.
Incorporating training examples that emphasize tool-specific argument formats may help preserve live call accuracy.

\section{Conclusion}
\label{sec:conclusion}

In this work, we investigate LLM post-training for direct function calling and observe limited additional gains from DPO and GRPO after SFT.
We propose Tools Inside-Out (TIO), a two-stage post-training framework that introduces Reason-Filtered Replay (RFR) and Hard-Negative Refusals (HNR) for continued SFT.
RFR uses reasoning for training data selection, while HNR constructs challenging refusal examples to improve the model's understanding of tool capabilities.
Comprehensive experiments across Llama and Qwen models demonstrate that TIO consistently improves BFCL single-turn accuracy under both LoRA and full-parameter fine-tuning and surpasses the published results of reason-then-call baselines.

\textbf{Limitations and Future Work.}
We focus on single-turn function calling, following the evaluation setting considered in prior work.
Extending TIO to multi-turn tool use, where successive calls depend on previous interactions, remains an interesting direction.
Future work could also investigate whether reasoning-based data selection and hard-negative construction can provide more informative training signals for reinforcement learning.

\bibliographystyle{unsrtnat}
\bibliography{refs}

\clearpage
\appendix
\counterwithin{table}{section}
\counterwithin{figure}{section}
{\centering\LARGE\bfseries Supplementary Material\par}
\medskip

{\small
\setlength{\parindent}{0pt}
\setlength{\parskip}{0pt}
\newcommand{\appendixentry}[1]{%
  \hyperref[#1]{\textbf{\ref*{#1}}\quad\nameref*{#1}}\nobreak\dotfill\ \pageref{#1}\par
}
\appendixentry{app:reproduction}
\appendixentry{app:full-parameter}
\appendixentry{app:post-training}
\appendixentry{app:lora-results}
\appendixentry{app:prompt-sensitivity}
}
\medskip

\section{Data Construction and Reproducibility}
\label{app:reproduction}

\subsection{ToolACE Splits and Training Recipe}
\label{app:lora-recipe}

We extract requests and reference calls from ToolACE~\citep{liu2025toolace} and assign call examples to the first four categories in \cref{tab:function-calling-categories}.
Refusal examples pair a request with another example's tool set, excluding sets containing a reference tool or a general-purpose tool that could fulfill the request, and use \texttt{[]} as the target.
Each category is shuffled using seed 42 and split into 500 training and 200 test examples at the example level, allowing tool definitions to be shared across splits.
Both TIO components use the training split, and the held-out test set is fixed across training variants.

\Cref{tab:app-lora-config} summarizes the shared training configuration for both LoRA stages.
We use each model's chat template. The initial SFT stage uses seed 42, and TIO continuation uses seeds 42, 1, and 2.

\begin{table}[!htbp]
  \centering\small
  \caption{Training configurations for both stages of the main LoRA experiments.}
  \label{tab:app-lora-config}
  \begin{tabular*}{\linewidth}{@{\extracolsep{\fill}}llll@{}}
    \toprule
    Model configuration & Value & Training configuration & Value \\
    \midrule
    LoRA rank / $\alpha$ & 16 / 32 & Optimizer & AdamW \\
    Target modules & Q, K, V, O & Learning rate & $2\times10^{-4}$ \\
    LoRA dropout & 0.05 & LR scheduler & Cosine \\
    Maximum sequence length & 2,560 & Warmup steps & 10 \\
    Training precision & BF16 & Epochs per stage & 2 \\
    Completion-only loss & Enabled & Microbatch / accumulation & 4 / 4 \\
    Gradient checkpointing & Enabled & Effective batch size & 16 \\
    \bottomrule
  \end{tabular*}
\end{table}

\subsection{Reason-Filtered Replay}
\label{app:rfr-data}

We append the following text to each training question's system prompt before sampling.

\begin{quote}
\small\ttfamily\raggedright
Before answering, reason step by step inside <reason></reason> tags: which function applies, what each required parameter means, and what exact value it takes from the question. Then put the final answer inside <tool></tool> tags.\\
Respond in exactly this shape:\\
<reason>your reasoning</reason><tool>[Func Name(key="value")]</tool>\\
This replaces the output format stated above: the answer ALWAYS goes inside <tool></tool>. When no function can be used, output <tool>[]</tool> -- never a bare [].
\end{quote}

We sample eight responses per training example with a temperature of 1.0 and a top-$p$ value of 1.0.
\Cref{tab:app-rfr-counts} reports the number of retained samples for each model after applying the filtering criteria described in \cref{sec:rfr}.

\begin{table}[!htbp]
  \centering\small
  \caption{Training examples retained by RFR. Each category starts with 500 examples.}
  \label{tab:app-rfr-counts}
  \begin{tabular}{lcccccc}
    \toprule
    Model & Simple & Multiple & Parallel & Parallel Multiple & Refusal & Total \\
    \midrule
    Llama-3.2-3B & 306 & 108 & 359 & 229 & 139 & 1,141 \\
    Qwen2.5-3B & 439 & 396 & 403 & 329 & 11 & 1,578 \\
    Qwen2.5-7B & 454 & 428 & 430 & 401 & 247 & 1,960 \\
    \bottomrule
  \end{tabular}
\end{table}

\subsection{Hard-Negative Refusals and Their Control}
\label{app:hnr-data}

We construct the paired ordinary and hard-negative refusal examples as described in \cref{sec:hnr}.
Each tool set contains four distinct tools, and each tool occurs in at most five examples per dataset.
When an initially selected hard-negative tool exceeded this limit, we kept it in five examples and reselected the tool for the remaining examples.
The length of the ordinary tool-description block is constrained to 80--120\% of its paired hard-negative block in characters.

\Cref{tab:app-hnr-sources} reports the sources of the 500 hard-negative examples, which contain 235 distinct hard-negative tools. The previously reviewed tools comprise 152 tools.
Retained and reselected TF-IDF candidates are tools kept from the initial construction and tools chosen in this replacement step, respectively.
Following the language-model review, we manually spot-check 40 hard-negative examples (20 retained and 20 reselected) and 10 background-tool sets. All spot checks pass.

\begin{table}[!htbp]
  \centering\small
  \caption{Source of the 500 hard-negative tools. Error is the sampled failure-to-abstain rate of the rank-16 attention LoRA SFT checkpoint before continuation.}
  \label{tab:app-hnr-sources}
  \begin{tabular}{lcc}
    \toprule
    Candidate source & Examples & Error (\%) \\
    \midrule
    In the request's TF-IDF top 24, retained & 78 & 31.6 \\
    In the request's TF-IDF top 24, reselected & 115 & 51.7 \\
    Previously reviewed tools & 303 & 6.7 \\
    Keyword search & 4 & 0.0 \\
    \bottomrule
  \end{tabular}
\end{table}

Before continued fine-tuning, the attention-only LoRA SFT checkpoint achieves refusal accuracies of 99.48\% and 79.13\% on the ordinary and hard-negative examples, respectively, based on eight samples per prompt at a temperature of 1.0.

\section{Full-Parameter Fine-Tuning}
\label{app:full-parameter}

\textbf{Training Configurations.}
\Cref{tab:app-full-parameter-config} summarizes the training configurations used in both stages of the full-parameter experiments in \cref{sec:full-parameter-results}.
The 3B models are trained on one device, and the 7B model is trained on two devices.
We save BF16 weights and reload the SFT checkpoint as FP32 for continuation.

\begin{table}[!htbp]
  \centering\small
  \caption{Training configurations for both stages of the full-parameter experiments.}
  \label{tab:app-full-parameter-config}
  \begin{tabular*}{\linewidth}{@{\extracolsep{\fill}}llll@{}}
    \toprule
    Training configuration & Value & Implementation & Value \\
    \midrule
    Optimizer & AdamW & Maximum sequence length & 2,560 \\
    Learning rate & $3\times10^{-6}$ & Parameter precision & FP32 \\
    LR scheduler & Cosine & Mixed precision & BF16 \\
    Warmup steps & 20 & Gradient checkpointing & Enabled \\
    Epochs per stage & 2 & Completion-only loss & Enabled \\
    Effective batch size & 32 & Gradient accumulation & 8 \\
    Random seed & 42 & Microbatch per device (3B / 7B) & 4 / 2 \\
    \bottomrule
  \end{tabular*}
\end{table}

\textbf{Results.}
\Cref{tab:app-full-parameter-alt-prompts} evaluates the same checkpoints as \cref{tab:full-parameter-main} using the added \texttt{[]} instruction for Llama and the official BFCL prompt for Qwen.

\begin{table}[!htbp]
  \centering\small
  \caption{Full-parameter results under the alternative BFCL prompts. Scores are percentages.}
  \label{tab:app-full-parameter-alt-prompts}
  \begin{tabular}{llcccc}
    \toprule
    Model & Training stage & {Non-live Calls} & {Live Calls} & {Refusal} & {Overall} \\
    \midrule
    Llama-3.2-3B & SFT & 87.75 & 69.87 & 57.36 & 71.66 \\
    & TIO & 87.23 & 61.66 & 77.79 & \textbf{75.56} \\
    \addlinespace
    Qwen2.5-3B & SFT & 85.90 & 72.98 & 42.70 & 67.19 \\
    & TIO & 85.81 & 71.35 & 61.78 & \textbf{72.98} \\
    \addlinespace
    Qwen2.5-7B & SFT & 88.75 & 77.28 & 47.58 & 71.20 \\
    & TIO & 88.08 & 73.06 & 70.30 & \textbf{77.15} \\
    \bottomrule
  \end{tabular}
\end{table}

TIO consistently improves overall BFCL accuracy across all three models under the alternative evaluation prompts, achieving gains of 3.90, 5.79, and 5.94 percentage points, respectively, computed before rounding.

\section{Post-Training Baselines and Diagnostics}
\label{app:post-training}

\subsection{Direct Preference Optimization}
\label{app:dpo}

\textbf{Training Objective.}
We use the merged SFT checkpoint as the fixed reference policy $\pi_{\mathrm{ref}}$ and the starting point for the policy $\pi_\theta$. Given a prompt $x$ and preferred and rejected responses $y_c$ and $y_r$, the objective is
\begin{equation*}
  -\log\sigma\left(\beta\left[
  \log\frac{\pi_\theta(y_c\mid x)}{\pi_{\mathrm{ref}}(y_c\mid x)}
  -\log\frac{\pi_\theta(y_r\mid x)}{\pi_{\mathrm{ref}}(y_r\mid x)}
  \right]\right).
\end{equation*}

\textbf{Preference Data and Training Configuration.}
We draw eight responses per training prompt and 32 per refusal prompt, where incorrect outputs are rare. The ToolACE scorer identifies a correct answer as preferred and a semantically incorrect answer as rejected. We exclude formatting-only errors. This yields 844 preference pairs. Adding reference answers for 127 difficult questions with no sampled correct answer increases the set to 971 pairs.
The setting after the initial sweep uses $\beta=0.5$ and a learning rate of $1.5\times10^{-5}$. The near-miss variant chooses a rejected response close to the preferred one and uses a learning rate of $5\times10^{-5}$. With an SFT term, we add $\lambda$ times the loss on the preferred response.

\textbf{Evaluation Results.}
\Cref{tab:app-dpo-variants} reports the performance of the DPO variants and their shared SFT checkpoint.

\begin{table}[!htbp]
  \centering\small
  \caption{DPO variants from the merged Llama SFT checkpoint. Scores are percentages. The SFT term in this table uses $\lambda=0.1$.}
  \label{tab:app-dpo-variants}
  \begin{tabular}{lccc}
    \toprule
    Setting & {ToolACE} & {BFCL Overall} & {BFCL Refusal} \\
    \midrule
    SFT checkpoint & 75.0 & 69.7 & 53.9 \\
    DPO & 75.0 & 69.8 & 58.2 \\
    DPO, near-miss rejection & 74.5 & 70.7 & 56.5 \\
    DPO + reference answers & 74.8 & 69.9 & 57.1 \\
    DPO + SFT term & 74.6 & 69.6 & 57.6 \\
    DPO + reference answers + SFT term & 75.1 & 69.8 & 57.1 \\
    \bottomrule
  \end{tabular}
\end{table}

\textbf{Preference Margin Analysis.}
\Cref{tab:app-dpo-sweep} reports the hyperparameter sweep and the changes in sequence log probability for preferred and rejected responses.

\begin{table}[!htbp]
  \centering\small
  \caption{DPO sweep and changes in mean sequence log probability between the first and final validation evaluations.}
  \label{tab:app-dpo-sweep}
  \begin{tabular}{cccccc}
    \toprule
    $\beta$ & Learning rate & Preferred $\Delta$ & Rejected $\Delta$ & Format errors & {ToolACE (\%)} \\
    \midrule
    0.1 & $5\times10^{-5}$ & $-6.93$ & $-21.39$ & 163 & 65.1 \\
    0.5 & $5\times10^{-5}$ & $-1.41$ & $-6.69$ & 59 & 72.1 \\
    0.5 & $1.5\times10^{-5}$ & $-0.25$ & $-1.83$ & 10 & 75.0 \\
    \bottomrule
  \end{tabular}
\end{table}

In all three sweep settings, the preference gap grows as rejected responses lose more probability than preferred responses. For the reference-answer data, raising $\lambda$ to 0.5 or 1.0 leaves ToolACE between 74.8\% and 75.0\%, with BFCL overall around 69.9\%. The preferred-response log probabilities still fall in those runs.

\subsection{Group Relative Policy Optimization}
\label{app:grpo}

\textbf{Sampling and Reward Design.}
GRPO~\citep{shao2024deepseekmath} starts from the same merged SFT checkpoint. For each prompt $x$, we sample $G=8$ responses $y_i$ at temperature 1.0.
The scorer assigns each response a reward $r_i$. It gives 0 to unparseable calls, 0.2 for an incorrect function name, 0.3 for an incorrect number of calls, 0.4 to 0.9 for partly correct arguments, and 1 for a complete match. Refusal rewards are binary.

\textbf{Advantage Estimation.}
The advantage $A_i$ compares each reward with the mean reward $\bar r$ of the group.
\begin{equation*}
  A_i =
  \begin{cases}
    (r_i-\bar r)/(\sigma_r+\delta), & \text{first run}, \\
    r_i-\bar r, & \text{subsequent runs}.
  \end{cases}
\end{equation*}
Here $\sigma_r$ is the standard deviation of the group rewards, and $\delta$ is a small constant for numerical stability. The subsequent runs omit standard-deviation scaling, following Dr.\ GRPO~\citep{liu2025understanding}.

\textbf{Training Objective.}
The trainer averages the clipped policy loss over generated tokens, with no KL penalty. For one group, the loss and its probability ratio are
\begin{equation*}
  \begin{aligned}
    \mathcal{L}_{\mathrm{GRPO}}
      &= -\frac{1}{\sum_i |y_i|}\sum_{i=1}^{G}\sum_{t=1}^{|y_i|}
      \min\!\left\{\rho_{i,t}A_i,\,
        \operatorname{clip}(\rho_{i,t},1-\epsilon,1+\epsilon)A_i\right\}, \\
    \rho_{i,t}
      &= \frac{\pi_\theta(y_{i,t}\mid x,y_{i,<t})}
              {\pi_{\mathrm{old}}(y_{i,t}\mid x,y_{i,<t})}.
  \end{aligned}
\end{equation*}
Here $\pi_\theta$ is the policy being optimized, $\pi_{\mathrm{old}}$ is the policy at sampling time, and $\epsilon$ sets the clipping range. All tokens in a response share its advantage $A_i$.

\textbf{Training Variants.}
One variant makes four optimization passes over each rollout batch. Another uses 197 training prompts with 16 samples per prompt. Those prompts admit both correct and incorrect sampled responses.
The final variant uses all 2,500 training prompts and combines GRPO with a reference-answer loss averaged over the target tokens of each prompt and then over prompts in each batch $\mathcal{B}$.
\begin{equation*}
  \begin{aligned}
    \mathcal{L}_{\mathrm{ref}} &= -\frac{1}{|\mathcal{B}|}\sum_{(x,y)\in\mathcal{B}}
    \frac{1}{|y|}\sum_{t=1}^{|y|}\log\pi_\theta(y_t\mid x,y_{<t}), \\
    \mathcal{L}_{\mathrm{GRPO+SFT}} &= \mathcal{L}_{\mathrm{GRPO}} + 0.1\,\mathcal{L}_{\mathrm{ref}}.
  \end{aligned}
\end{equation*}
Its continued-SFT control uses the same training examples and optimizer step count. The added supervision and the full prompt pool both differ from the earlier GRPO runs.

\textbf{Evaluation Results.}
\Cref{tab:app-grpo-variants} reports the results of the GRPO variants and the matched continued-SFT control.

\begin{table}[!htbp]
  \centering\small
  \caption{GRPO variants and the matched continued-SFT control. Scores are percentages.}\label{tab:app-grpo-variants}
  \begin{tabular}{lccc}
    \toprule
    Setting & {ToolACE} & {BFCL Overall} & {BFCL Refusal} \\
    \midrule
    SFT checkpoint & 75.0 & 69.7 & 53.9 \\
    GRPO with standard-deviation scaling & 75.2 & 68.7 & 51.6 \\
    GRPO with centered advantages & 75.1 & 69.2 & 53.4 \\
    GRPO, four updates per rollout batch & 75.1 & 69.3 & 52.6 \\
    GRPO on 197 hard prompts & 75.0 & 68.9 & 52.2 \\
    GRPO + SFT term, all prompts & 75.5 & 69.8 & 55.3 \\
    Continued SFT, all prompts & 74.8 & 69.2 & 52.9 \\
    \bottomrule
  \end{tabular}
\end{table}

\Cref{tab:app-grpo-variants} reports the second-epoch result for the matched comparison.
In a separate paired evaluation of the 197-prompt recipe, fixed-setting ToolACE accuracy changes from 75.2\% to 75.0\% with attention-only LoRA.

\begin{figure}[!htbp]
  \centering
  \includegraphics[width=\linewidth]{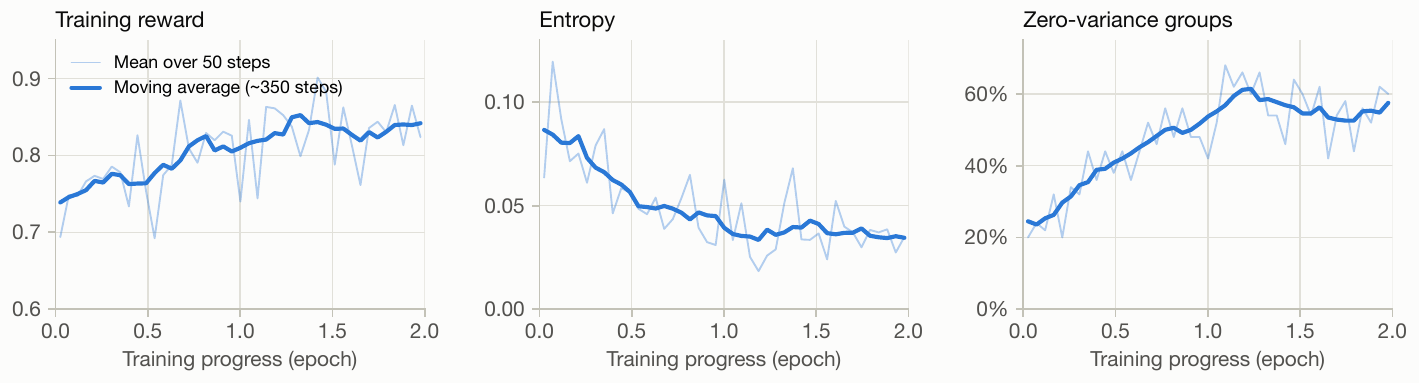}
  \caption{Training reward, entropy, and the proportion of groups with identical rewards in the first GRPO run.}\label{fig:app-grpo-training}
\end{figure}

\textbf{Training Dynamics.}
In the GRPO run with standard-deviation scaling (\cref{fig:app-grpo-training}), mean training reward rises from 0.75 to 0.84. Output entropy falls by 56\%, and the share of groups with identical rewards rises from 26.5\% to 54.6\%. Such groups have zero relative advantage. On held-out ToolACE, 88.4\% of greedy outputs are unchanged. Taken together, these measurements are consistent with probability concentrating on existing responses.

\section{Additional LoRA Results}
\label{app:lora-results}

\textbf{Main LoRA Results.}
\Cref{tab:app-lora-main} reports the BFCL and held-out ToolACE results under the evaluation settings used in \cref{sec:main-results}.
The last column gives the individual BFCL overall scores for the three TIO continuation seeds.

\begin{table}[!htbp]
  \centering\small
  \caption{BFCL and held-out ToolACE accuracy (\%) for the main LoRA experiments. Individual BFCL overall scores for TIO are listed in seed order 42, 1, and 2.}
  \label{tab:app-lora-main}
  \begin{tabular}{lcccccc}
    \toprule
    Stage & {Non-live Calls} & {Live Calls} & {Refusal} & {Overall} & {ToolACE} & Overall by seed \\
    \midrule
    \multicolumn{7}{l}{\textit{Llama-3.2-3B-Instruct, official prompt}} \\
    Base model & 85.94 & 61.66 & 40.11 & 62.57 & 55.0 & -- \\
    LoRA SFT & 86.50 & 68.10 & 54.10 & 69.57 & 75.0 & -- \\
    TIO & 86.88 & 64.37 & 73.68 & \textbf{74.97} & 74.2 & 74.62 / 74.68 / 75.62 \\
    \midrule
    \multicolumn{7}{l}{\textit{Qwen2.5-3B-Instruct, added \texttt{[]} instruction}} \\
    Base model & 80.79 & 65.95 & 72.18 & 72.98 & 63.6 & -- \\
    LoRA SFT & 85.52 & 70.91 & 63.38 & 73.27 & 75.7 & -- \\
    TIO & 86.31 & 70.91 & 74.93 & \textbf{77.38} & 75.1 & 77.46 / 77.25 / 77.45 \\
    \midrule
    \multicolumn{7}{l}{\textit{Qwen2.5-7B-Instruct, added \texttt{[]} instruction}} \\
    Base model & 85.44 & 74.76 & 75.79 & 78.66 & 66.1 & -- \\
    LoRA SFT & 89.23 & 77.79 & 72.72 & 79.91 & 79.8 & -- \\
    TIO & 88.55 & 73.06 & 81.91 & \textbf{81.17} & 80.2 & 80.98 / 81.31 / 81.22 \\
    \bottomrule
  \end{tabular}
\end{table}

\textbf{Per-Seed Ablation Results.}
\Cref{tab:app-llama-ablation-seeds} presents the individual continuation results for the replay selection and hard-negative refusal experiments described in \cref{sec:rfr-ablation,sec:hnr-ablation}.

\begin{table}[!htbp]
  \centering\small
  \caption{Per-seed results for the RFR and HNR ablations on Llama-3.2-3B-Instruct.}
  \label{tab:app-llama-ablation-seeds}
  \begin{tabular}{lccc}
    \toprule
    Training data & Seed 42 & Seed 1 & Seed 2 \\
    \midrule
    \multicolumn{4}{l}{\textit{BFCL Overall (\%)}} \\
    RFR-selected replay & 72.04 & 70.96 & 71.67 \\
    All 2,500 examples & 67.98 & 67.94 & 67.57 \\
    Category-matched random & 68.40 & 66.98 & 66.59 \\
    Unstratified random & 68.11 & 68.95 & 67.94 \\
    \midrule
    \multicolumn{4}{l}{\textit{Correct refusals out of 1,124}} \\
    Original data + ordinary refusals & 547 & 517 & 525 \\
    Original data + hard-negative refusals & 624 & 623 & 586 \\
    RFR + ordinary refusals & 591 & 644 & 585 \\
    TIO & 758 & 792 & 772 \\
    \bottomrule
  \end{tabular}
\end{table}

\section{Additional Qwen Results and Error Analysis}
\label{app:prompt-sensitivity}

\textbf{Qwen Results under Different Prompts.}
We evaluate the same Qwen checkpoints with the official BFCL prompt and with the refusal instruction from our ToolACE training prompts appended after the function list.
\begin{quote}
\small\ttfamily\raggedright
If none of the functions can be used, or the question lacks the parameters required by the functions, output exactly: []
\end{quote}
Both conditions use the same greedy decoding settings and BFCL scorer.

\begin{table}[!htbp]
  \centering\small
  \caption{Qwen LoRA results under the two BFCL prompt conditions. Scores are percentages. Each continuation row averages seeds 42, 1, and 2.}
  \label{tab:app-qwen-prompt}
  \begin{tabular}{l*{8}{c}}
    \toprule
    & \multicolumn{4}{c}{Official prompt} & \multicolumn{4}{c}{Added \texttt{[]} instruction} \\
    \cmidrule(lr){2-5}\cmidrule(lr){6-9}
    Training setting & {Non-live} & {Live} & {Refusal} & {Overall} & {Non-live} & {Live} & {Refusal} & {Overall} \\
    \midrule
    \multicolumn{9}{l}{\textit{Qwen2.5-3B-Instruct}} \\
    Base model & 79.77 & 65.66 & 61.60 & 69.01 & 80.79 & 65.95 & 72.18 & 72.98 \\
    LoRA SFT & 85.67 & 71.50 & 35.85 & 64.34 & 85.52 & 70.91 & 63.38 & 73.27 \\
    Category-matched replay & 84.65 & 71.48 & 18.88 & 58.33 & 84.94 & 71.38 & 47.19 & 67.83 \\
    RFR only & 86.46 & 72.59 & 39.32 & 66.12 & 86.87 & 72.37 & 64.40 & 74.55 \\
    Ordinary refusals & 84.69 & 71.26 & 35.88 & 63.94 & 84.58 & 70.81 & 60.69 & 72.03 \\
    HNR only & 84.59 & 71.08 & 45.54 & 67.07 & 84.42 & 69.31 & 68.65 & 74.12 \\
    TIO & 85.85 & 72.51 & 51.82 & \textbf{70.06} & 86.31 & 70.91 & 74.93 & \textbf{77.38} \\
    \midrule
    \multicolumn{9}{l}{\textit{Qwen2.5-7B-Instruct}} \\
    Base model & 85.94 & 74.61 & 68.03 & 76.19 & 85.44 & 74.76 & 75.79 & 78.66 \\
    LoRA SFT & 89.25 & 77.35 & 63.82 & 76.81 & 89.23 & 77.79 & 72.72 & 79.91 \\
    RFR only & 88.51 & 75.01 & 63.83 & 75.78 & 88.83 & 74.34 & 76.77 & 79.98 \\
    HNR only & 86.76 & 74.88 & 67.40 & 76.35 & 87.52 & 74.09 & 76.17 & 79.26 \\
    TIO & 88.48 & 74.46 & 69.58 & \textbf{77.51} & 88.55 & 73.06 & 81.91 & \textbf{81.17} \\
    \bottomrule
  \end{tabular}
\end{table}

Adding the refusal instruction increases the number of correctly answered refusal questions for the Qwen2.5-3B SFT checkpoint from 352 to 643 out of 1,124.
As shown in \cref{tab:app-qwen-prompt}, TIO improves overall accuracy over SFT and both individual components on both Qwen models under either prompt condition.

\textbf{Live Call Error Analysis.}
Under the official prompt, the Qwen LoRA checkpoints return at most two literal empty lists on the 1,351 live questions that require a call.
The added refusal instruction increases the frequency of these errors, as shown in \cref{tab:app-qwen-empty}.

\begin{table}[!htbp]
  \centering\small
  \caption{Literal empty lists on live call questions under the added instruction. Each set of three counts is ordered by seed 42, 1, and 2.}
  \label{tab:app-qwen-empty}
  \begin{tabular}{lcc}
    \toprule
    Training setting & Qwen2.5-3B & Qwen2.5-7B \\
    \midrule
    Base model & 32 & 22 \\
    LoRA SFT & 10 & 12 \\
    RFR only & 8 / 6 / 8 & 24 / 21 / 19 \\
    HNR only & 33 / 20 / 30 & 28 / 30 / 23 \\
    TIO & 45 / 46 / 45 & 42 / 36 / 40 \\
    \bottomrule
  \end{tabular}
\end{table}

We also count live call questions with string-value errors in which the predicted value is a strict portion of an accepted answer.
On Qwen2.5-7B, the average count increases from 30 to 66 under the official prompt and from 28 to 72 with the added instruction after TIO. RFR alone also yields 68 such errors under the added instruction, supporting the argument formatting analysis in \cref{sec:live-call-tradeoff}.

\end{document}